\documentclass[runningheads]{llncs}

\usepackage[T1]{fontenc}
\usepackage{graphicx}
\usepackage{amsmath}
\usepackage{amssymb}
\usepackage{booktabs}
\usepackage{array}
\usepackage{xcolor}
\definecolor{loopblue}{RGB}{0,101,161}
\definecolor{looporange}{RGB}{201,105,0}
\definecolor{loopgreen}{RGB}{0,132,96}

\renewcommand{\eqref}[1]{Equation~\ref{#1}}

\graphicspath{{figures/}{fig/}}

\usepackage{algorithm}
\usepackage{algorithmic}

\usepackage{listings}
\usepackage{url}

\newcommand{\Dceil}{\Delta_{\mathrm{ceiling}}}
\newcommand{\Dloop}{\Delta_{\mathrm{loop}}}

\newcommand{\copen}{c_{\mathrm{open}}}
\newcommand{\ceilarm}{\mathrm{ceil}}

\newcommand{\parhead}[1]{\textbf{#1.}}

\usepackage{cite}
\usepackage[hidelinks]{hyperref}

\begin{document}

\title{Does a Learned Divider Pay?\\ An Audit of Neural Divide-and-Conquer for Large-Scale Combinatorial Optimisation}
\titlerunning{Does a Learned Divider Pay?}

\author{Viktor Mihaylov\inst{1} \and
Alex Schutz\inst{2} \and
Nick Hawes\inst{2} \and
Victor-Alexandru Darvariu\inst{3}}
\authorrunning{V. Mihaylov et al.}

\institute{
BOLD Lab, Department of Engineering Science, University of Oxford \and
Oxford Robotics Institute, Department of Engineering Science, University of Oxford \and
School of Electrical and Electronic Engineering, University of Sheffield\\
\email{viktor.mihaylov@univ.ox.ac.uk}}

\maketitle
\begingroup
\renewcommand{\thefootnote}{}
\footnotetext{\footnotesize{The work of Viktor Mihaylov and Victor-Alexandru Darvariu was primarily performed while affiliated with the Oxford Robotics Institute.}}
\endgroup

\begin{abstract}
Divide-and-conquer paradigms have become increasingly popular for combinatorial optimisation (CO), offering an effective mechanism to scale neural approaches to large problems.
Recent frameworks such as Unified Divide-and-Conquer (UDC) use a neural divider and aim for compatibility with any downstream conqueror.
However, prior works evaluate performance solely end-to-end without isolating the divider's contribution, leaving its impact poorly understood.
To bridge this gap, we systematically evaluate the performance of UDC when paired with neural and heuristic dividers on large-scale CO benchmarks with up to $10^4$ nodes.
Simple heuristic initialisation, such as random insertion for routing and greedy-by-degree for MIS, is found to match or outperform the UDC learned divider, with the largest gaps at the largest scale.
Furthermore, our analysis reveals that, while local repair loops dominate at small scales, the headroom that can be exploited by a better divider increases with problem size. 
These findings stress the importance of evaluating individual components in neural CO and the competitiveness of simple heuristics relative to learned dividers on common benchmarks.

\end{abstract}

\section{Introduction}
Combinatorial optimisation has broad applicability in diverse domains ranging from classic resource allocation to modern applications in synthetic biology and machine learning~\cite{papadimitriou1998combinatorial,laporte1992vehicle,naseri2020application,bengio2021machine}. Prior work in neural combinatorial optimisation (NCO) has produced constructive solvers that approach optimal performance on small instances \cite{kool2019am,kwon2020pomo}. However, the quality of their solutions degrades sharply as instances grow, and training directly at scale is impractical \cite{joshi2022generalization}.

To overcome this limitation, decomposition has emerged as one of the leading strategies for handling large-scale instances. In this approach, a \emph{divider} partitions a large instance into multiple sub-problems. Subsequently, a \emph{conqueror} solves each part independently, and the resulting sub-solutions are \textit{combined} into a valid global solution. Methods of this form have been successfully implemented for the Travelling Salesperson Problem (TSP), the Capacitated Vehicle Routing Problem (CVRP), and their variants \cite{kim2021lcp,li2021delegate,zong2022rbg,pan2023htsp,cheng2023so,hou2023tam,ye2024glop}. 
Such works learn the divider when paired with a fixed conqueror \cite{li2021delegate,zong2022rbg,hou2023tam,ye2024glop} or jointly with the conqueror \cite{kim2021lcp,pan2023htsp,zheng2024udc}. However, performance is reported mainly end-to-end. Only a few works test the divider separately in ablations against a random or heuristic baseline \cite{li2021delegate,cheng2023so,pan2023htsp,ye2024glop,zheng2024udc}, leaving the value of the learned divider unclear.

\begin{figure}[t]
\centering
\includegraphics[width=0.76\textwidth]{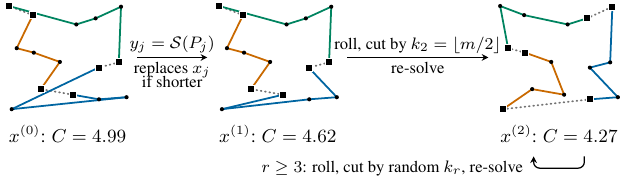}
\caption{Each UDC iteration~\cite{zheng2024udc} cuts, re-solves, and reunites
tour segments, keeping shorter paths. The initial tour $x^{(0)}$ shows the
first cut (\textcolor{loopblue}{$P_1$}, \textcolor{looporange}{$P_2$},
\textcolor{loopgreen}{$P_3$}), pinned endpoints (squares), and frozen
edges (dotted lines). Stages~1 and~2 produce $x^{(1)}$ and $x^{(2)}$ with
$k_1=k_2=\lfloor m/2\rfloor$. For $r\ge3$, $k_r$ is drawn uniformly
from $\{1,\ldots,m\}$.}
\label{fig:loop}
\end{figure}

In this work, we carry out a systematic evaluation to isolate and quantify the benefit of learned dividers relative to cheaper heuristic alternatives. To do so, we focus on Unified Divide-and-Conquer (UDC) \cite{zheng2024udc}, a representative state-of-the-art framework. Its iterative repair loop (Figure~\ref{fig:loop}) applies the divide-and-conquer procedure repeatedly. UDC is problem-agnostic and is compatible with various conqueror algorithms, enabling a broad and controlled evaluation.

The \textit{first contribution} of our paper is a comparison of UDC's learned divider against standard construction heuristics across TSP, CVRP, and Maximum Independent Set (MIS) when paired with several learning-based and heuristic conquerors. We find that simple heuristics (i.e., random insertion on routing problems \cite{rosenkrantz1977insertion} and greedy-by-degree on MIS \cite{halldorsson1997greed}) match or beat the learned divider at every instance size tested, with the largest margins at the largest sizes.

Our \textit{second contribution} is a protocol that compares the gain from running the repair loop to its full budget ($\Dloop$) with the most a divider could gain once that budget is spent ($\Dceil$). We call $\Dloop/\Dceil$ the \emph{headroom ratio}. At conventional benchmark sizes, the full loop gains more than a reference-quality divider could, while the room a better divider could exploit grows with instance size $n$. The learned dividers we evaluate fail to capture this growing headroom.

\section{Related Work}

Prior implementations of neural divide-and-conquer span a diverse range of component choices. Existing frameworks for NCO differ in which of the two stages (partitioning or sub-solving) is learned and how the other is represented, and in whether the procedure stops after a single pass. In iterative frameworks, the merged solution is decomposed again, the new sub-problems are solved, and any solution that yields an improvement in the overall objective function is retained. We refer to these successive refinement cycles as the \textit{repair loop}.
Li et al.~\cite{li2021delegate} propose learning to delegate (L2D) which learns which sub-problem to re-solve and delegates the solving to LKH-3~\cite{helsgaun2017lkh3}, while RBG learns the division itself and admits either a heuristic or a learned regional conqueror~\cite{zong2022rbg}. TAM learns to construct the sub-routes of a CVRP autoregressively and solves each with an attention model or LKH-3, with no repair loop, thus achieving real-time inference~\cite{hou2023tam}. GLOP learns both stages but trains them in separate phases, the conqueror first, while for large-scale TSP it learns no partition, cutting a random insertion tour into fixed-length segments~\cite{ye2024glop,rosenkrantz1977insertion}. H-TSP learns both stages and trains them jointly, pre-training only the conqueror as a warm-up~\cite{pan2023htsp}. SO learns a single sub-path network and selects the next sub-problem by greedy improvement over that network's own outputs~\cite{cheng2023so}. LCP revises a learned initial solution by cutting it into fixed-length consecutive segments at a rolling offset~\cite{kim2021lcp}.

Several recent papers question the necessity of learned components in NCO, showing that simple heuristics or sparsification can match learned decoders, search spaces, or graph representations without performance loss. Xia et al.~\cite{xia2024rethinking} and Pan et al.~\cite{pan2026beyond} show that parameter-free priors match the learned heatmaps~\cite{fu2021attnmcts,qiu2022dimes,sun2023difusco} that guide MCTS-based TSP solvers. Classic greedy algorithms and established solvers such as
KaMIS~\cite{lamm2019exactly} have been shown to match or beat learned MIS
solvers~\cite{bother2022whatswrong,angelini2023modern,wu2026unrealized}. However, these works only focus on direct solution decoders. In a decoder, mis-scoring a single edge has an immediate and localised cost. In a divider, the cost of a poor decision can be partly absorbed by the downstream conqueror.

Divide-and-conquer frameworks rarely evaluate learned versus heuristic dividers beyond limited ablations \cite{li2021delegate,cheng2023so,pan2023htsp,ye2024glop,zhou2025dualopt,chin2026neuralcfrs,karaahmetoglu2026adaptive,ouyang2025l2seg}. Notably, UDC reports that its dividing policy gives results similar to random insertion on TSP with up to 2,000 nodes~\cite[App.~E.3]{zheng2024udc}, and it replaces the policy with random insertion for 10,000 and 100,000 nodes after finding that the policy loses effectiveness when generalised to 10,000 nodes~\cite[App.~D.5]{zheng2024udc}. We address these gaps by providing the first systematic benchmark across multiple dimensions: we extend evaluation beyond TSP to CVRP and MIS instances with up to 7,000 nodes, use various learning-based and heuristic conqueror algorithms, evaluate across varied sampling widths over independently trained seeds, and establish empirical bounds on potential divider performance.

\section{Preliminaries}
\label{sec:prelim}

\parhead{The Repair Loop} We adopt the aforementioned UDC framework~\cite{zheng2024udc}, in which a divider constructs an initial solution $x_0$ using a construction heuristic, a learned policy, or a reference solution. Unlike frameworks whose divider partitions the instance directly, UDC partitions $x_0$ by a fixed rule, so dividers differ only in how $x_0$ is produced. A \emph{learned} divider forms $x_0$ via a trained neural network, termed the \emph{dividing policy} in UDC. A \emph{conquering stage} cuts the current solution into sub-problems $P_1, \dots, P_K$ of at most $m$ nodes (Figure~\ref{fig:loop}a) and re-solves each with a conqueror $\mathcal{S}$. For each $P_j$ we write $x_j$ for the current sub-solution in it and $y_j = \mathcal{S}(P_j)$ for the sub-solution returned by the conqueror. Both are feasible solutions of $P_j$ and the one that minimises the sub-problem cost $c$ is retained. We write $C$ for the objective value of a whole solution. The partition, together with $P_j$, $x_j$, $y_j$ and $c$, depends on the problem. Starting from $x^{(0)} = x_0$, each \textit{stage} $r = 1, 2, \dots$ maps the current solution to $x^{(r)} \;=\; \mathrm{DCR}_{\mathcal{S}, m}\bigl(x^{(r-1)}, \xi_r\bigr)$, where $\xi_r$ is the stage's randomness and $\mathrm{DCR}$ is named after UDC's Divide-Conquer-Reunion scheme, whose conquer and reunion steps are stages $r = 1$ and $r = 2$. The stage replaces each $x_j$ by $y_j$ if $c(y_j) < c(x_j)$ and keeps $x_j$ otherwise. Each sub-problem keeps its boundary fixed, so $C$ equals the sum of sub-problem costs $c$ plus invariant terms determined by problem topology (specifically, inter-segment edges for routing and frozen vertices for MIS). Thus, total cost is non-increasing across stages: $C(x^{(r)}) \le C(x^{(r-1)})$ for all $r$ and $x_0$.

\noindent \parhead{Instantiations} We evaluate three problems in standard form: TSP and CVRP on points drawn uniformly from the unit square, and MIS on Erd\H{o}s--R\'enyi~\cite{erdos1959random} and random geometric graphs~\cite{dall2002random}.

\noindent \emph{TSP.} Stage $r$ \emph{rolls} the current tour $x^{(r-1)}$, a
node sequence $\tau = (\tau_1,\dots,\tau_n)$, by $k_r$ positions, replacing it
by the cyclic shift $(\tau_{k_r+1},\dots,\tau_n,\tau_1,\dots,\tau_{k_r})$, with
$k_1 = k_2 = \lfloor m/2 \rfloor$ and $k_r \sim \mathrm{Unif}\{1,\dots,m\}$ for
$r \ge 3$. It then cuts the rolled tour into $K = \lfloor n/m \rfloor$ contiguous
segments $\sigma_1,\dots,\sigma_K$ of $m$ nodes.
The sub-problem $P_j$ seeks to find the minimum-length open path within $\sigma_j$ subject to fixed boundary nodes. The current segment $x_j=\sigma_j$ and the conqueror output $y_j$ serve as feasible open paths and are evaluated under the cost function $\copen$, defined as the path length excluding the closing edge.\\
\noindent \emph{CVRP.} Following UDC \cite{zheng2024udc}, we apply angular re-ranking before each stage: routes are sorted by the polar angle of their mean customer position relative to the depot, ensuring spatially adjacent routes are contiguous in sequence. A segment spanning multiple routes thus draws customers from a localised region. Finally, these re-ranked routes are concatenated into a single customer sequence, which is rolled and cut as in TSP.
A segment $\sigma_j$ can contain the end of one route and the start
of another, so $P_j$ is an \emph{open} CVRP on the customers of $\sigma_j$, with fixed boundary nodes, and the partial routes at either end carrying
the residual capacity of the routes they belong to. The current part $x_j$ is
the set of routes and partial routes through these customers, the sub-solution
$y_j$ is another feasible set with the same fixed ends, and $\copen$
is the total length of the routes and partial routes in the set.\\
\noindent \emph{MIS.} The current solution is an independent set $I \subseteq V$. Stage
$r$ draws a subset $U \subseteq V$ of $m = 200$ vertices uniformly at random. The
part of $I$ outside $U$, $I \setminus U$, is held fixed. A vertex of $U$ is
\emph{admissible} if it has no neighbour in $I \setminus U$, and $A \subseteq U$
denotes the admissible vertices. The single sub-problem $P_1$ is MIS on the
induced subgraph $G[A]$. The current part $x_1 = I \cap U$ is a feasible
solution of $P_1$: since $I$ is independent, no vertex of $I \cap U$ has a
neighbour in $I \setminus U$, so $I \cap U \subseteq A$. With cost
$c(y) = -\lvert y \rvert$, the stage replaces $I$ by $(I \setminus U) \cup y_1$
if the conqueror output $y_1$ strictly improves the cost, and keeps $I$
otherwise. The union is independent because $y_1 \subseteq A$ and $y_1$ is
independent in $G[A]$. While this follows UDC faithfully so results are directly comparable, we note that sub-problems are sampled randomly rather than directly induced by the divider's output, and thus the experiments only assess the initialisation for subsequent local improvement.

\noindent \parhead{Best-of-$\alpha$ and Evaluation Metrics} For each instance, we run the pipeline $\alpha$ times, each run starting from its own initial solution and refining it through $r$ stages of the repair loop, and keep the run with the best final solution. We refer to $\alpha$ as the \textit{sampling width}.
Performance is reported as a normalised ratio relative to a reference baseline, where lower values indicate superior performance and $1.0$ denotes the reference baseline:
\begin{equation}
g_i(\pi,\alpha, r) \;=\;
\begin{cases}
  \widehat{C}_{i,\alpha}(r) \,/\, C_{i,\mathrm{ref}}, & \text{TSP, CVRP}\\[4pt]
  \lvert I_{i,\mathrm{ref}} \rvert \,/\, \lvert \widehat{I}_{i,\alpha}(r) \rvert, & \text{MIS}
\end{cases}
\label{eq:ratio}
\end{equation}
Instance $i$ has initial solution $x_0$ drawn from divider $\pi$, $\widehat{C}_{i,\alpha}(r)$ denotes the best-of-$\alpha$ cost at stage $r$, and $\widehat{I}_{i,\alpha}(r)$ the corresponding best-of-$\alpha$ independent set. The denominators are the instance's reference solution: $C_{\mathrm{i,ref}}$ is its cost and $I_{\mathrm{i,ref}}$ the reference independent set, each computed once per instance. 
We invert the ratio for MIS to align the definition of all objectives with the goal of minimisation.

\noindent \parhead{The Learned Divider} For the learned divider, we use UDC's official code~\cite{zheng2024udc_code} for both training and evaluation. We modify it only to resolve runtime errors and align implementation details with the paper. %
Upon acceptance, we will publicly release our codebase, including these changes and the experiment configurations needed to reproduce the reported results.
The divider uses a 12-layer edge-gated anisotropic graph neural network \cite{bresson2018gated} whose edge embeddings define a heatmap. On TSP and CVRP the network encodes the instance once, and a lightweight head re-derives the heatmap from the partial solution every $m$ of the construction steps that produce the initial solution $x_0$. On MIS the network outputs one score per vertex, computed once. Run $a$ of the $\alpha$ runs starts from the $a$-th highest-scoring vertex and repeatedly adds the highest-scoring vertex with no selected neighbour.

Rather than optimising for the raw cost of $x_0$, the policy is trained via REINFORCE \cite{williams1992reinforce}, baselined against the $\alpha$-sample mean. The divider reward is \(R(x_0)=-C(x^{(r_{\mathrm{train}})})\), where \(x^{(0)}=x_0\) and \(x^{(r_{\mathrm{train}})}\) is obtained after \(r_{\mathrm{train}}=2\) stages. When jointly trained, the conqueror is updated on the same rollouts by its REINFORCE loss over several sampled sub-solutions per sub-problem.

\section{Methodology}

\noindent \textbf {Experimental Setup}. To evaluate the learned divider against domain-specific baselines, the instance size $n$, conqueror $\mathcal{S}$, sub-problem size $m$, sample width $\alpha$, and stage count $r_\textrm{max}$ are held constant across all dividers. Let $g_i(\pi) = g_i(\pi,\alpha,r)$ denote the performance ratio (\eqref{eq:ratio}) on instance $i$ when drawing the initial state $x_0$ from distribution $\pi$. The paired difference on instance $i$ is defined as $d_i = g_i(\pi_{\mathrm{learned}}) - g_i(\pi_{\mathrm{heur}})$, with $d_i > 0$ indicating that the learned divider underperforms. We investigate whether the learned divider improves on a construction heuristic, corresponding to $\bar d < 0$, where
$\bar{d} = \mathbb{E}_i \bigl[d_i\bigr] = \mathbb{E}_i \bigl[g_i(\pi_{\mathrm{learned}}) - g_i(\pi_{\mathrm{heur}})\bigr]$. The primary baseline distribution $\pi_{\mathrm{heur}}$ is set to random insertion for TSP and CVRP, and greedy-by-degree for MIS, which repeatedly adds a vertex of minimum residual degree.

\noindent \parhead{A Training-Free Empirical Bound on Headroom}
We define a \emph{ceiling divider} ($\ceilarm$) that feeds the loop a high-quality reference solution, which needs no trained divider. If the reference is optimal, then $g_i(\ceilarm,\alpha,r) = 1 \le g_i(\pi,\alpha,r)$ for every instance $i$, stage $r$, width $\alpha$ and initialiser $\pi$. Only the Concorde references (TSP, $n \le 2000$) are optimal, so elsewhere $\Dceil$ is an empirical rather than a strict bound. Let $\bar g(\pi,\alpha,r) = \mathbb{E}_i[g_i(\pi,\alpha,r)]$ denote the mean ratio over instances. Any divider's improvement over $\pi_{\mathrm{heur}}$ is then bounded by:

\begin{equation}
\Dceil(\alpha, r) = \bar g(\pi_{\mathrm{heur}},\alpha, r) - \bar g(\ceilarm,\alpha, r).
\label{eq:dceil}
\end{equation}
To isolate the effect of the divider from the gain attributed to the repair loop, we compare $\Dceil$ against the performance gain obtained by scaling the iteration budget from its training operating point to the full evaluation budget:
\begin{equation}
\Dloop(\pi) = \bar g(\pi,\alpha_{\min}, 2) - \bar g(\pi,\alpha_{\max}, r_{\max}).
\label{eq:dloop}
\end{equation}
We evaluate $\Dloop$ for $\pi_{\mathrm{heur}}$ with $(\alpha_{\min}, \alpha_{\max}, r_{\max}) = (1, 50, 250)$. We propose the ratio $\Dloop / \Dceil$ as a key diagnostic tool, terming it the \emph{headroom ratio}. $\Dceil$ is read at $(\alpha_{\max}, r_{\max})$, the endpoint of $\Dloop$, which makes it the headroom left once that budget is spent. For any reference the two sum to the initial headroom, $\Dloop(\pi_{\mathrm{heur}}) + \Dceil(\alpha_{\max}, r_{\max}) = \bar g(\pi_{\mathrm{heur}},\alpha_{\min}, 2) - \bar g(\ceilarm,\alpha_{\max}, r_{\max})$. A ratio above $1$ therefore means the loop budget closed more than half of it, so gains come from the repair loop and $\alpha$ rather than from the divider. When the reference is optimal, $\bar g(\ceilarm,\alpha,r) = 1$ for every $(\alpha, r)$ and the initial headroom is the full gap to optimality. 
Crucially, both $\Dceil$ and $\Dloop$ can be evaluated independently of divider training.

\section{Experiments}

Each divider is paired with a fixed conqueror. For the experiment in Table~\ref{tab:e1}, the conqueror is trained jointly with the divider: ICAM \cite{zhou2024icam} for TSP and CVRP, and an anisotropic graph neural network \cite{bresson2018gated} for MIS. In Table~\ref{tab:e2}, which does not involve a trained divider, we employ standard domain solvers: LKH-3 \cite{helsgaun2017lkh3} for TSP, PyVRP \cite{Wouda_Lan_Kool_PyVRP_2024} for CVRP, and the exact branch-and-reduce solver KaMIS \cite{lamm2019exactly} for MIS. Reference solutions in \eqref{eq:ratio} are computed using Concorde \cite{applegate2006traveling} or LKH-3 for TSP, PyVRP for CVRP ($60$\,s budget up to $n = 1000$ and $1800$\,s above), and ReduMIS \cite{DBLP:journals/heuristics/LammSSSW17} for MIS ($60$\,s budget). Unless otherwise stated, we report results over $10$ independent random seeds and compute $95\%$ confidence intervals. On instances with sizes $n < 5000$ we use $\alpha=50$, while for $n \ge 5000$ the learned divider is evaluated at $\alpha = 1$ due to limited computational budgets.

\begin{figure}[t]
\centering
\includegraphics[width=0.8\textwidth]{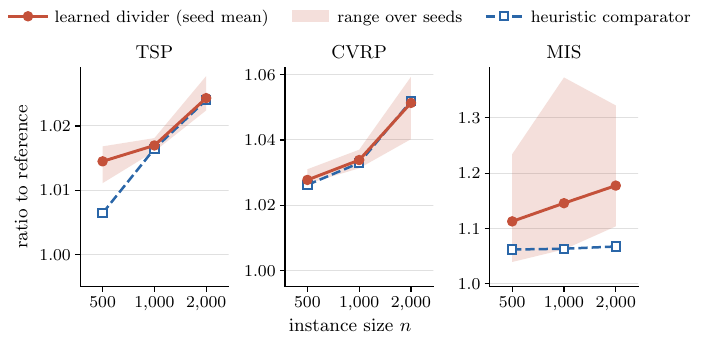}
\caption{Performance ratios at $r_{\max} = 250$ as a function of $n$. Lines show ratios to the reference over held-out instances (lower is better), and for MIS we plot the reciprocal $\lvert I_{\mathrm{ref}}\rvert / \lvert I \rvert$. As $n$ grows, the gap narrows slightly for TSP/CVRP, and increases for MIS.}
\label{fig:e1}
\end{figure}

\noindent \parhead{Divider Quality Assessment} Our first experiment compares trained dividers against domain-specific baselines on held-out instances, evaluating two procedures for generating initial solutions $x_0$. Each configuration is benchmarked both at the training operating point ($r_\textrm{train} = 2$) and at the maximum stage count ($r_{\max} = 250$). As detailed in Table~\ref{tab:e1}, the heuristic baseline matches or outperforms the learned divider across all reported settings, and at $r_{\max}$ no row shows a learned win whose $95\%$ interval excludes zero. The largest routing gaps are at $n \ge 5000$, so the learned divider does worst on the large instances that decomposition is meant for. Figure~\ref{fig:e1} illustrates the absolute ratios between both variants as a function of $n$. Although the repair loop mitigates much of this gap by $r_{\max}$, the degree of recovery varies with problem scale. For single-draw evaluations at $n \ge 5000$ ($\alpha = 1$), a substantial gap persists across the full budget for both routing problems. The gap is not offset by speed: at $n \ge 5000$ the learned divider builds $x_0$ in $0.2$-$2.2$\,s on an H200 GPU and random insertion in $0.2$-$1.9$\,s on one CPU thread. On MIS our 10 seeds average $40.4$ vertices at $r_{\max}$ on UDC's test graphs~\cite{qiu2022dimes}, below UDC's reported single-seed value of $43.8$.

\begin{table}[t]
\centering
\scriptsize
\setlength{\tabcolsep}{4pt}
\caption{Paired difference $\bar{d}$ between the learned and heuristic dividers ($\bar{d} > 0$ means the learned divider lost), with $95\%$ intervals over ten seeds. At $r_{\max}$ the interval excludes zero in $11$ of $14$ rows (all losses for the learned divider), and the other $3$ are ties.}
\label{tab:e1}
\begin{tabular}{llcccr}
\toprule
Problem & $n$ & Conqueror & $\alpha$ & $\bar{d}$ ($r_\mathrm{train}{=}2$) & $\bar{d}$ ($r_{\max}=250$) \\
\midrule
TSP  & 500       & ICAM         & 50 & $+0.0053$ & $+0.0081 \pm 0.0011$ \\
TSP  & 1000      & ICAM         & 50 & $-0.0000$ & $+0.0005 \pm 0.0004$ \\
TSP  & 2000      & ICAM         & 50 & $+0.0098$ & $+0.0003 \pm 0.0012$ \\
\addlinespace
TSP  & 5000      & ICAM         & 1  & $+0.0605$ & $+0.0387 \pm 0.0159$ \\
TSP  & 10000     & ICAM         & 1  & $+0.0977$ & $+0.0697 \pm 0.0272$ \\
\addlinespace
CVRP & 500       & ICAM         & 50 & $+0.0055$ & $+0.0015 \pm 0.0007$ \\
CVRP & 1000      & ICAM         & 50 & $-0.0052$ & $+0.0009 \pm 0.0011$ \\
CVRP & 2000      & ICAM         & 50 & $+0.0077$ & $-0.0005 \pm 0.0044$ \\
\addlinespace
CVRP & 5000      & ICAM         & 1  & $+0.1963$ & $+0.0344 \pm 0.0120$ \\
CVRP & 7000      & ICAM         & 1  & $+0.3375$ & $+0.0578 \pm 0.0061$ \\
\addlinespace
MIS & 500 ER      & AGNN & 50 & $+0.1583$ & $+0.0509 \pm 0.0371$ \\
MIS & 700--800 ER & AGNN & 50 & $+0.3266$ & $+0.0757 \pm 0.0696$ \\
MIS & 1000 ER     & AGNN & 50 & $+0.2579$ & $+0.0823 \pm 0.0691$ \\
MIS & 2000 ER     & AGNN & 50 & $+0.4601$ & $+0.1100 \pm 0.0403$ \\
\bottomrule
\end{tabular}
\end{table}

\noindent \parhead{Headroom and Scale Analysis} To isolate the divider's contribution, we examine how performance headroom ($\Delta_{\text{ceiling}}$) compares to the gains achieved through the loop budget ($\Delta_{\text{loop}}$). As shown in Table~\ref{tab:e2}, the dominance of the loop budget shifts as problem scale $n$ grows. In every domain, the headroom ratio contracts at larger scales, although on CVRP it first rises. This pattern reflects the diverging dynamics of the two metrics: the performance ceiling expands with instance size, while the loop's gain shrinks (on CVRP, only beyond $n = 2000$). Nonetheless, across a wide range of scales, the loop budget yields gains that meet or exceed the achievable headroom defined by reference solvers, showing that iterative refinement remains a primary driver of performance.

\begin{table}[!tb]
  \centering
  \scriptsize
  \setlength{\tabcolsep}{4pt}
  \caption{Headroom ratio of the heuristic divider. $\Dceil$ is read at $(\alpha, r) = (50, 250)$ and $\Dloop$ is the gain from $(1, 2)$ to $(50, 250)$. A ratio above $1$ indicates that scaling up the repair loop contributed more to performance than the potential gain from a better divider. ``$*$'' denotes an exact solver, and thus $\Dceil$ is a strict bound in the indicated rows and an empirical one elsewhere.}
  \label{tab:e2}
  \begin{tabular}{llccrrr}
    \toprule
    Problem & $n$ & Reference & $\alpha_{\max}$ & $\Dceil$ & $\Dloop$ & $\Dloop/\Dceil$ \\
    \midrule
    TSP  & 500       & Concorde$^*$ & 50 & $+0.0051$ & $+0.0219$ & $4.29\times$ \\
    TSP  & 1000      & Concorde$^*$ & 50 & $+0.0152$ & $+0.0198$ & $1.30\times$ \\
    TSP  & 2000      & Concorde$^*$ & 50 & $+0.0227$ & $+0.0175$ & $0.77\times$ \\
    TSP  & 5000      & LKH-3      & 50 & $+0.0303$ & $+0.0146$ & $0.48\times$ \\
    \addlinespace
    CVRP & 500       & PyVRP      & 50 & $+0.0046$ & $+0.0678$ & $14.74\times$ \\
    CVRP & 1000      & PyVRP      & 50 & $+0.0066$ & $+0.1319$ & $19.94\times$ \\
    CVRP & 2000      & PyVRP      & 50 & $+0.0356$ & $+0.1875$ & $5.27\times$ \\
    CVRP & 5000      & PyVRP      & 50 & $+0.0432$ & $+0.1284$ & $2.97\times$ \\
    CVRP & 7000      & PyVRP      & 50 & $+0.0444$ & $+0.1117$ & $2.52\times$ \\
    \addlinespace
    MIS  & 700--800 ER  & ReduMIS  & 50 & $+0.0608$ & $+0.0870$ & $1.43\times$ \\
    MIS  & 700--800 RGG & ReduMIS  & 50 & $+0.0037$ & $+0.0298$ & $8.10\times$ \\
    MIS  & 2000 RGG     & ReduMIS  & 50 & $+0.0219$ & $+0.0129$ & $0.59\times$ \\
    \bottomrule
  \end{tabular}
\end{table}

\section{Discussion and Conclusion}

We evaluated the contribution of UDC's learned divider, which induces partitions in routing problems and provides initial solutions for local improvement in MIS. Simple heuristics consistently match or outperform the learned divider, with the largest deficits on the largest routing instances. The headroom analysis shows a scale-dependent transition: on TSP and MIS random geometric graphs the estimated headroom expands with problem size and eventually overtakes the gain from the loop budget, while on CVRP the gap narrows without being closed at the scales tested. UDC's learned divider fails to exploit this headroom.

Our findings show that iterative repair and loop repetition dominate initial solution quality, frequently masking the sub-optimality of learned dividers. We argue that work on learned dividers should report heuristic and reference-based ceiling dividers as comparators. While learned dividers offer limited benefits on the benchmarks studied here, they remain a promising direction for problems with richer interaction structures, where effective decompositions may be harder to capture through simple heuristics. Future work could test other learned divider architectures and assess performance on real-world instances.

\bibliographystyle{splncs04}
\bibliography{refs}

\end{document}